\documentclass[10pt,twocolumn,letterpaper]{article}
\usepackage{cvpr}              %

\usepackage[normalem]{ulem}

\definecolor{cvprblue}{rgb}{0.21,0.49,0.74}
\usepackage[pagebackref,breaklinks,colorlinks,allcolors=cvprblue]{hyperref}

\def\confName{CVPR}
\def\confYear{2027}

\title{SwiftCam: Retaking Dynamic Videos from One Moving View to Another}

\author{%
    Bin Han\textsuperscript{1}\thanks{These authors contributed equally.}\quad%
    Hanmo Zhang\textsuperscript{1}\footnotemark[1]\quad%
    Yeying Jin\textsuperscript{2}\thanks{Corresponding authors.}\quad%
    Songhua Liu\textsuperscript{1}\footnotemark[2]\\[2pt]
    \textsuperscript{1} Shanghai Jiao Tong University
    \textsuperscript{2} National University of Singapore\\[2pt]
    {\small\ttfamily cnhanb@gmail.com\quad hammershock@sjtu.edu.cn\quad jinyeying@u.nus.edu\quad liusonghua@sjtu.edu.cn}
}

\teaser{%
    \includegraphics[width=\linewidth]{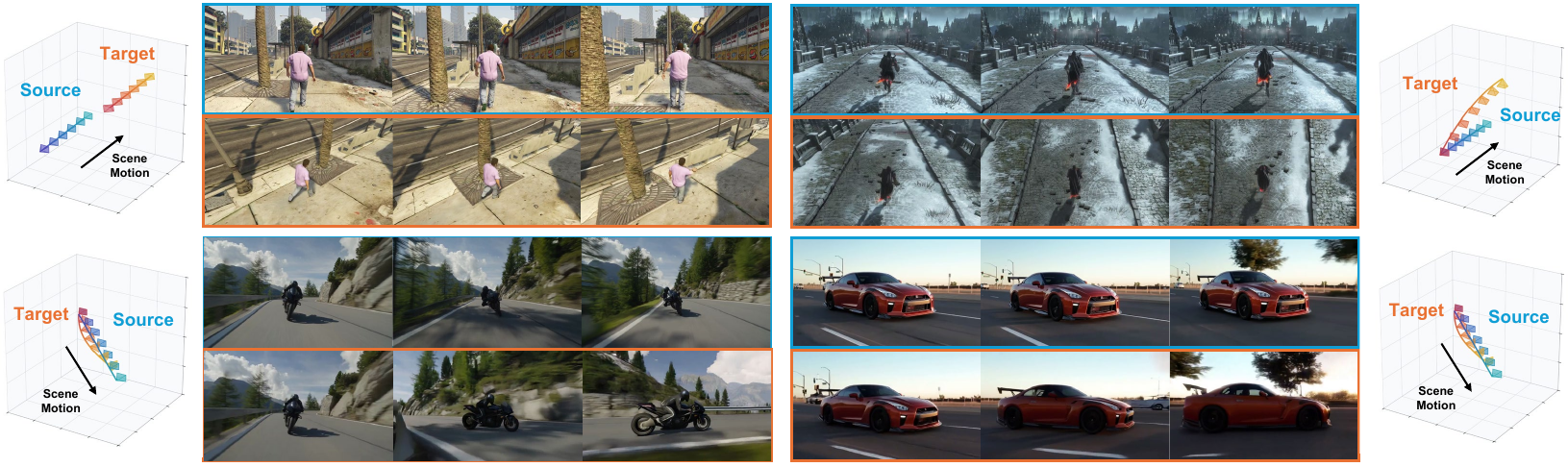}
    \caption{
    \textbf{Synchronized retaking of highly dynamic scenes.}
    SwiftCam retakes pedestrian motion and high-speed driving from independently moving source and target cameras, preserving subject appearance and action timing along prescribed target trajectories.
    Source frames (blue) and retakes (orange) are shown alongside the camera trajectories and the direction of scene motion.
    }
    \label{fig:teaser}
}
\begin{document}
\maketitle
\begin{abstract}
Camera-controlled video retaking synthesizes a synchronized view of a source video along a prescribed camera trajectory.
Preserving the same evolving event becomes challenging when rapid subject motion coincides with independently moving source and target cameras.
We present SwiftCam, a framework for synchronized retaking in such highly dynamic scenes.
SwiftCam expresses each target camera relative to its synchronized source camera, separating instantaneous viewpoint changes from accumulated source-camera motion.
Trainable frame-wise attention layers exchange information between synchronized views, while a frozen video diffusion backbone handles temporal modeling.
We further introduce Patch-wise Projective Positional Encoding (P$^2$-RoPE), which incorporates patch-local projective geometry into attention matching and value aggregation.
For training and evaluation, we introduce \mbox{SyncMotion}, a synthetic multi-view dataset capturing pedestrian motion and high-speed driving with synchronized and calibrated moving cameras.
Experiments on SyncMotion demonstrate improved visual quality and camera accuracy while preserving cross-view synchronization, with competitive performance on real-world videos.
Project page: \url{https://hanbin92381.github.io/SwiftCam/}.
\end{abstract}

\section{Introduction}
\label{sec:intro}

Recent advances in video generation have enabled increasingly realistic and temporally coherent visual content~\cite{ho2022video,singer2022make,blattmann2023stable,yang2025cogvideox,wan2025wan}, while camera control provides a means to specify how an evolving scene should be observed.
Beyond generating new videos, camera-controlled video retaking aims to reproduce an existing event from a prescribed camera trajectory~\cite{van2024gcd,bai2025recammaster}.
Given a source video, the model synthesizes a synchronized target-view video that preserves the underlying appearance, actions, and event timing while following the requested viewpoints.
This capability supports applications such as cinematic reframing, alternative-view replay, and the reuse of captured footage, where changing the viewpoint should not change the event being depicted.

These requirements become particularly challenging in highly dynamic scenes captured by moving cameras.
When recording a fast-moving vehicle, for example, the subject undergoes substantial motion while the source camera continuously translates and rotates to follow it.
A requested retake may introduce an additional change of viewing direction or camera position, producing a target trajectory that differs from the source trajectory.
The model must therefore preserve the same evolving event while handling subject motion, source-camera motion, and target-view changes simultaneously.
Rapidly changing visibility and occlusion further complicate cross-view correspondence, making accurate viewpoint control and temporal synchronization difficult to achieve together.

Existing camera-controlled video retaking and dynamic view synthesis
methods have made important progress, but sustained high-speed
tracking remains challenging.
ReCamMaster supports diverse camera changes through synchronized
multi-view training data built around animated characters~\cite{bai2025recammaster}.  %
ReDirector further addresses dynamic input-camera trajectories
and variable-length videos, but reports difficulties under extreme
object and camera motion, particularly when large dynamic objects
dominate the frame~\cite{park2026redirector}.
Geometry-guided methods use depth estimation, point tracking,
or explicit warping to guide generation~\cite{zhang2025recapture,yu2025trajectorycrafter,kim2025infcam},
making their effectiveness dependent on intermediate geometry
that can become unreliable under rapid motion and changing occlusions.
GCD and AnyView extend dynamic view synthesis to driving and robotics~\cite{van2024gcd,van2026anyview}.
However, their driving data often use viewpoints fixed relative to a shared ego vehicle, while synthetic object-centric settings differ from sustained tracking of subjects moving over large distances.
This motivates a focused study of synchronized retaking under the combined effects of rapid subject motion, continuous source-camera movement, and changing target viewpoints.

To address this problem, we introduce SwiftCam, a camera-controlled video retaking framework for highly dynamic scenes with moving cameras.
SwiftCam represents each target camera relative to its synchronized source camera, isolating the instantaneous cross-view transformation from accumulated source-camera motion.
We implement this formulation through added frame-wise attention layers that exchange information between synchronized source and target views, while the pretrained video backbone models temporal dynamics.
To provide finer-grained camera guidance within each frame pair, we propose Patch-wise Projective Positional Encoding (P$^2$-RoPE), which incorporates patch-local projective geometry into attention matching and value aggregation.
By training only the added attention layers and keeping the pretrained backbone frozen, we separate cross-view adaptation from backbone temporal modeling and extend the same interaction design to a causal video backbone for chunk-wise autoregressive retaking.
To support training and evaluation, we construct SyncMotion, a synthetic multi-view dataset capturing high-speed driving and pedestrian motion from diverse moving viewpoints.
Each event provides synchronized videos with calibrated camera trajectories.
Experiments demonstrate the effectiveness of SwiftCam in accurate camera control and synchronized video retaking under challenging dynamic and moving-camera conditions.

Our contributions are summarized as follows:
\begin{itemize}
    \item We introduce SwiftCam for synchronized video retaking in highly dynamic scenes with moving cameras.
    The framework combines per-frame relative camera control with frame-wise cross-view interaction and extends to causal video retaking.

    \item We propose P$^2$-RoPE, a patch-wise projective positional encoding that provides fine-grained geometric guidance for cross-view feature matching and aggregation.

    \item We introduce SyncMotion, a synchronized multi-view dataset of dynamic events with calibrated moving cameras, and systematically evaluate video retaking in high-speed tracking scenes.
\end{itemize}

\section{Related Work}
\label{sec:related}

\noindent\textbf{Video Retaking.}
Video retaking aims to reproduce an observed event from a given camera trajectory while preserving its appearance and temporal dynamics.
Existing approaches can be broadly divided into geometry-guided and direct generative methods.
Geometry-guided methods construct target-view cues through depth reprojection, point-cloud rendering, warping, or explicit reconstruction, and subsequently refine or inpaint them with video diffusion models~\cite{zhang2025recapture,yu2025trajectorycrafter,chen2025postcam}.
While providing strong geometric guidance, they remain sensitive to errors in the intermediate geometry, particularly under occlusion and complex motion.

Direct generative methods instead learn the source-to-target transformation from paired videos and camera trajectories without explicitly reconstructing the underlying dynamic scene.
GCD pioneered this direction for monocular dynamic novel-view synthesis, while ReCamMaster improved its generalization through stronger video conditioning and large-scale synchronized training data~\cite{van2024gcd,bai2025recammaster}.
More recent works extend this paradigm toward extreme novel views, limited view overlap, and variable-length video retaking~\cite{van2026anyview,park2026redirector}.
Nevertheless, free-camera retaking is commonly studied in scenes with stationary backgrounds or localized dynamics, whereas strongly dynamic settings such as driving often rely on fixed or rigidly coupled viewpoints.
Retaking rapidly evolving scenes with independently moving source and target cameras remains less explored and constitutes the focus of this work.

\noindent\textbf{Camera Control in Video Generative Models.}
Camera control is commonly introduced by encoding camera parameters as auxiliary conditions and injecting them into visual features.
Representative methods use pose embeddings, ray maps, or Pl\"ucker coordinates together with dedicated adapters or conditioning branches~\cite{he2025cameractrl,bahmani2025ac3d}.
Although effective, these formulations treat camera information as additional token features, leaving the corresponding cross-view geometric relations to be learned implicitly.

Recent works instead incorporate camera geometry into the positional transformations of attention.
PRoPE formulates complete camera projections as relative positional operators, enabling attention to directly model geometric relations between views~\cite{li2025prope}.
UCPE introduces token-level camera geometry by constructing a local coordinate frame for each token from its center ray and representing this frame in the global coordinate system, which allows each token to be embedded into RoPE with its own camera transform~\cite{zhang2026ucpe}.
ReRoPE adapts relative camera control to pretrained video transformers by repurposing RoPE channels, while ReDirector introduces rotary camera transformations together with aligned source-target positional coordinates for video retaking~\cite{li2026rerope,park2026redirector}.
Our work follows this direction, but focuses on introducing patch-wise projective geometry into source-target attention for finer camera control.

\begin{figure*}[t]
    \centering
    \includegraphics[width=\textwidth]{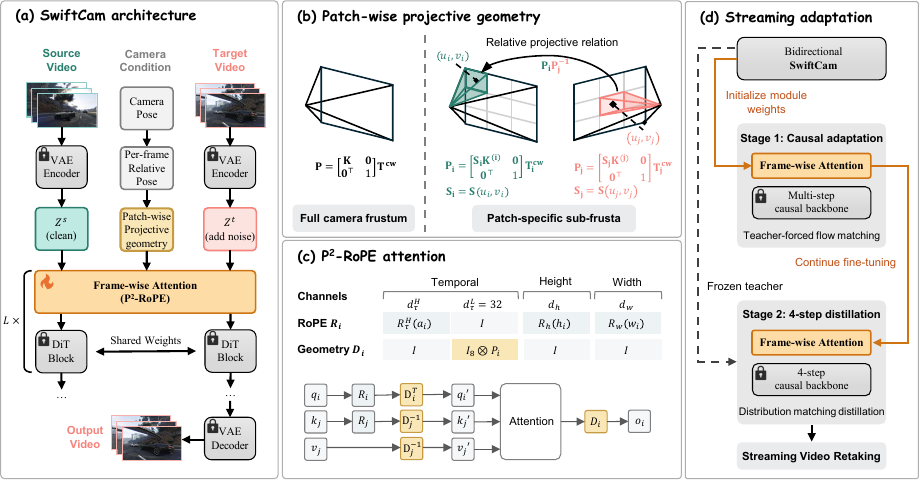}
    \caption{
    \textbf{Overview of SwiftCam.}
    \textbf{(a)} The source and target branches share a frozen video backbone.
    Trainable frame-wise attention connects source and target features at each time step using the relative camera pose for that frame.
    \textbf{(b)} Each patch center defines a local image coordinate system. Together with the camera intrinsics and pose, it determines a patch-specific projective operator $P_i$.
    \textbf{(c)} P$^2$-RoPE repurposes 16 low-frequency temporal RoPE pairs (32 channels per head) to encode patch geometry. The relative operator $P_iP_j^{-1}$ enters both query--key matching and value aggregation.
    \textbf{(d)} Starting from bidirectional SwiftCam, we fine-tune only the frame-wise attention modules on a frozen causal backbone using teacher-forced flow matching. We then continue fine-tuning these modules on a frozen four-step backbone using distribution matching distillation, with bidirectional SwiftCam as the frozen teacher. The resulting model generates the target video chunk by chunk.
    }
    \label{fig:overview}
\end{figure*}

\section{Method}
\label{sec:method}

\subsection{Problem Formulation}
\label{sec:problem}

Given a source video $V^s \in \mathbb{R}^{F \times H \times W \times 3}$, we aim to generate a synchronized target video $V^t$ that depicts the same evolving event from specified viewpoints.
The target video should follow the requested camera control while preserving subject appearance, scene dynamics, and event timing.

In highly dynamic scenes with moving cameras, the source and target cameras may move together while maintaining the same relative viewpoint.
We express the target camera pose relative to the source camera at each timestamp to distinguish changes in viewpoint from this shared motion.
The camera condition thus depends on the relative position and orientation of the two cameras, rather than how they move together.

Let $C_f^s, C_f^t \in SE(3)$ denote the source and target camera-to-world poses at frame $f$.
Using the synchronized source camera as the reference, we obtain the relative target pose $\Delta_f$:
\begin{equation}
    \overline{C}_f^s = I,
    \qquad
    \overline{C}_f^t = \Delta_f = (C_f^s)^{-1} C_f^t.
    \label{eq:relative_camera}
\end{equation}
Let $\Delta = \{\Delta_f\}_{f=1}^{F}$ denote the relative pose sequence and $K^s, K^t \in \mathbb{R}^{3 \times 3}$ the source and target camera intrinsics.
Conditioned on the source video and these camera parameters, we generate the target video as
\begin{equation}
    \widehat{V}^t \sim
    p_\theta\!\left(
        V^t \mid V^s, \Delta, K^s, K^t
    \right).
    \label{eq:retaking_task}
\end{equation}

\subsection{Model Architecture}
\label{sec:architecture}

\Cref{fig:overview} shows the architecture of SwiftCam.
The video autoencoder encodes the source and target videos $V^s$ and $V^t$ into latents $Z^s$ and $Z^t$, respectively.
During training, $Z^s$ remains clean as the visual condition, while noise is added to $Z^t$.
At inference, the target latent is initialized from Gaussian noise.

Following SynCamMaster~\cite{bai2025syncammaster}, we insert a frame-wise attention layer before each pretrained Wan DiT block.
At each latent frame $f$, the source and target tokens $x_f^s$ and $x_f^t$ are concatenated and jointly processed with P$^2$-RoPE to incorporate the relative camera condition.
The output tokens are split back into their respective streams and passed separately through the shared pretrained block.
The added layers handle synchronized cross-view interaction, while the backbone retains temporal modeling within each stream.

We freeze the video autoencoder, text encoder, and original Wan DiT.
Each added attention layer is initialized from the corresponding pretrained self-attention layer, and only the added layers are trained.
We adopt the standard conditional flow-matching objective used by the pretrained Wan model.
Let $Z_0^t$ denote the clean target latent and $Z_1^t\sim\mathcal{N}(0,I)$ denote Gaussian noise.
For a sampled timestep $\tau\in[0,1]$, the noisy target latent is constructed along the linear probability path
\begin{equation}
    Z_\tau^t = (1-\tau)Z_0^t + \tau Z_1^t.
    \label{eq:flow_path}
\end{equation}
The model predicts the corresponding velocity field conditioned on the clean source latent and camera conditions:
\begin{equation}
    \mathcal{L}_{\mathrm{FM}}
    =
    \mathbb{E}_{\tau,Z_0^t,Z_1^t}
    \left[
        \left\|
        v_\theta\!\left(
            Z_\tau^t,\tau \mid Z^s,\mathcal{C}
        \right)
        -
        (Z_1^t-Z_0^t)
        \right\|_2^2
    \right],
    \label{eq:flow_matching}
\end{equation}
where $\mathcal{C}=(\Delta,K^s,K^t)$ denotes the camera conditions defined in the previous subsection.

\subsection{Patch-wise Projective Positional Encoding}
\label{sec:p2rope}

\noindent\textbf{Patch-wise Projective Operators.}
A camera-level projective operator is shared by all tokens within a view, although these tokens correspond to different image regions.
We therefore make the operator depend on patch location to provide finer-grained geometry for synchronized source--target attention.
As illustrated in~\cref{fig:overview}, each patch corresponds to a local viewing frustum within the full camera view~\cite{hartley2003multiple,benthin2009efficient}.

Let token $i$ correspond to grid location $(h_i,w_i)$ on an $H_P \times W_P$ patch grid.
For an image of size $H \times W$, its patch center is
\begin{equation}
    u_i = \left(w_i+\frac{1}{2}\right)\frac{W}{W_P},
    \qquad
    v_i = \left(h_i+\frac{1}{2}\right)\frac{H}{H_P}.
    \label{eq:patch_center}
\end{equation}
We center the image coordinates at $(u_i,v_i)$ and normalize them by the image width and height:
\begin{equation}
    S_i =
    \begin{bmatrix}
        1/W & 0 & -u_i/W \\
        0 & 1/H & -v_i/H \\
        0 & 0 & 1
    \end{bmatrix},
    \qquad
    K_i = S_i K,
    \label{eq:patch_intrinsics}
\end{equation}
where $K$ is the intrinsic matrix of the camera associated with token $i$.

Let $\overline{C}_i$ denote the frame-local pose of the camera associated with token $i$, as defined in the problem formulation.
We construct the patch-wise projective operator as
\begin{equation}
    P_i = \mathcal{K}_i \overline{C}_i^{-1},
    \qquad
    \mathcal{K}_i =
    \begin{bmatrix}
        K_i & 0 \\
        0^\top & 1
    \end{bmatrix}.
    \label{eq:patch_projective}
\end{equation}
Tokens from the same view share the camera pose and intrinsics, but receive different operators $P_i$ through their patch centers.

\noindent\textbf{Selective RoPE Repurposing.}
Factorized 3D RoPE divides each attention head into temporal, height, and width bands, with $d=d_\tau+d_h+d_w$.
Previous work has identified redundancy in the low-frequency temporal bands of video RoPE~\cite{li2026rerope}.
In our frame-wise attention, synchronized target and source features occupy two adjacent temporal slots, indexed by $a_i=0$ and $a_i=1$, respectively.
The low-frequency temporal bands produce small phase differences between these slots.
Following ReRoPE~\cite{li2026rerope}, we repurpose these bands for patch-wise projective geometry while retaining the remaining temporal bands and all spatial bands.

In our Wan configuration, we use the 16 lowest-frequency
temporal pairs, corresponding to $d_\tau^L=32$ real-valued channels.
Writing $d_\tau=d_\tau^H+d_\tau^L$, the retained RoPE
for token $i$ is
\begin{equation}
    R_i =
    \operatorname{blkdiag}
    \left(
        R_\tau^H(a_i),
        I_{d_\tau^L},
        R_h(h_i),
        R_w(w_i)
    \right).
    \label{eq:retained_rope}
\end{equation}
The identity block removes the original rotary encoding
from the selected channels.

We embed the patch-wise operator $P_i$ into these channels:
\begin{equation}
    D_i =
    \operatorname{blkdiag}
    \left(
        I_{d_\tau^H},
        I_{d_\tau^L/4}\otimes P_i,
        I_{d_h},
        I_{d_w}
    \right),
    \label{eq:projective_embedding}
\end{equation}
where $\otimes$ denotes the Kronecker product.
Each group of four selected channels receives the $4\times4$ operator $P_i$, while $D_i$ acts as identity on the remaining channels.
These changes apply only to the added attention layers, leaving the original RoPE in the frozen backbone unchanged.

\noindent\textbf{Projective Relative Attention.}
Let $q_i,k_i,v_i\in\mathbb{R}^d$ denote the query, key, and value of token $i$ within an attention head.
Given $R_i$ and $D_i$, P$^2$-RoPE transforms them as
\begin{equation}
    q_i' = D_i^\top R_i q_i,
    \qquad
    k_i' = D_i^{-1}R_i k_i,
    \qquad
    v_i' = D_i^{-1}v_i.
    \label{eq:p2rope_qkv}
\end{equation}

For tokens $i$ and $j$, the attention score is
\begin{equation}
    s_{ij}
    =
    (q_i')^\top k_j'
    =
    q_i^\top R_i^\top
    (D_iD_j^{-1})
    R_j k_j,
    \label{eq:p2rope_score}
\end{equation}
with attention weights $\alpha_{ij}=\operatorname{softmax}_{j}(s_{ij}/\sqrt{d})$.
Within the repurposed channels, $D_iD_j^{-1}$ consists of copies of $P_iP_j^{-1}$, which accounts for both camera configuration and patch location.
The remaining channels retain the original RoPE relation $R_i^\top R_j$.

We aggregate the transformed values and apply $D_i$ to obtain the head output before the output projection:
\begin{equation}
    o_i
    =
    D_i\sum_j \alpha_{ij}v_j'
    =
    \sum_j \alpha_{ij}(D_iD_j^{-1})v_j.
    \label{eq:p2rope_output}
\end{equation}

Through $D_j^{-1}$ and $D_i$, the same relative projective operator also governs value aggregation.
P$^2$-RoPE thus incorporates patch-level camera geometry into both feature matching and aggregation.

\subsection{Extension to Streaming Retaking}
\label{sec:stream_retaking}

SwiftCam separates cross-view interaction from temporal modeling, allowing its learned frame-wise attention modules to be transferred to a causal video backbone while retaining per-frame camera representation and P$^2$-RoPE.

We build on the Wan2.1-1.3B-based Causal Forcing backbones~\cite{zhao2026causalforcing} through two-stage adaptation.
First, we initialize the frame-wise attention modules from the trained bidirectional SwiftCam model and adapt them to the multi-step causal backbone using teacher-forced flow matching.
We then transfer the adapted modules to the four-step backbone and optimize them through distribution matching distillation (DMD)~\cite{yin2024dmd}, using bidirectional SwiftCam as a frozen teacher.
Throughout both stages, the student backbone remains frozen, and only its frame-wise attention modules are optimized.

At inference, the model generates the target video autoregressively in chunks of three latent frames, using four denoising steps per chunk.
Each chunk is conditioned on the corresponding source frames and camera parameters, with separate source and target KV caches providing temporal context from preceding chunks.

\section{SyncMotion Dataset}
\label{sec:syncmotion_dataset}

\begin{figure}[t]
    \centering
    \includegraphics[width=\columnwidth]{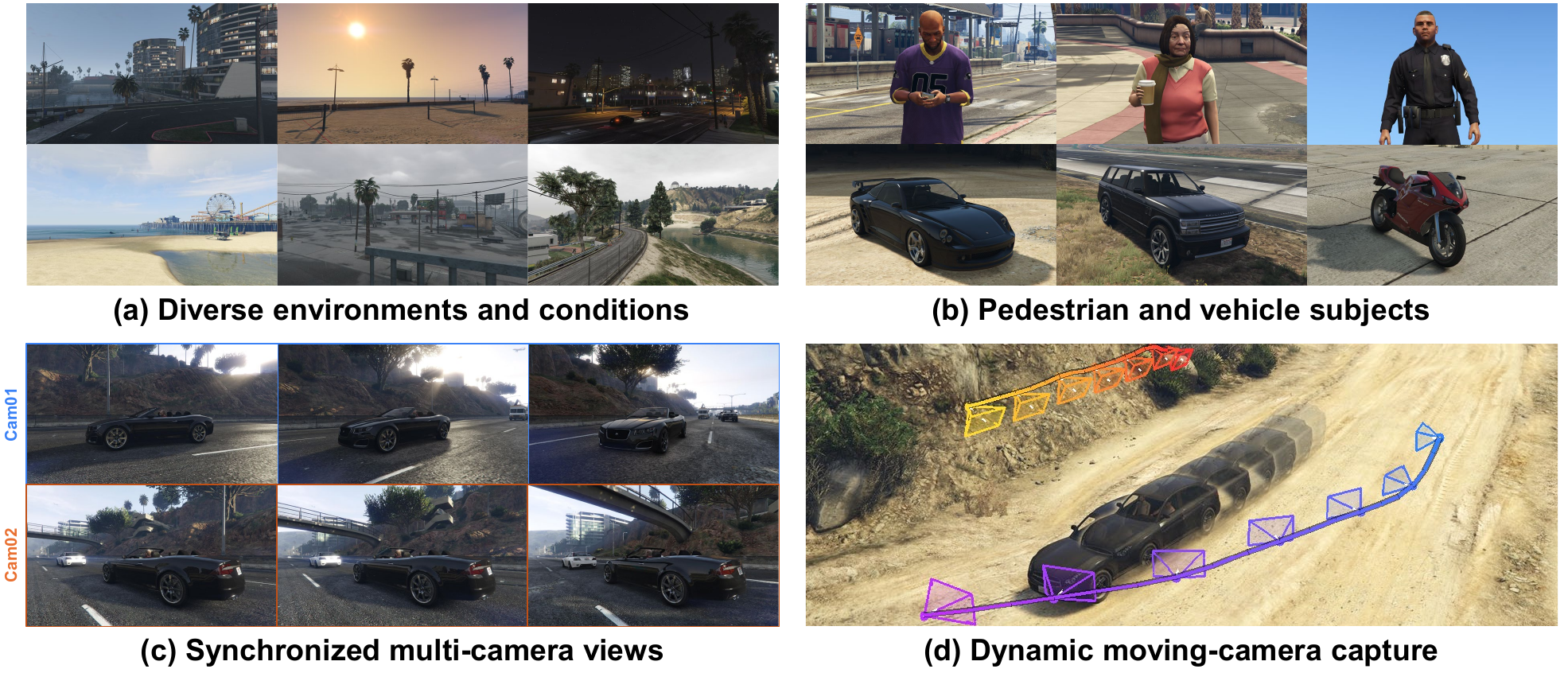}
    \caption{
    \textbf{Overview of SyncMotion.}
    (a) Events are collected across different environments, times of day, and weather conditions.
    (b) Diverse pedestrians and vehicles are captured in complex scenes with surrounding traffic and activity.
    (c) Each event is recorded by synchronized cameras, providing paired views of the same dynamic scene.
    (d) Moving-camera trajectories support video retaking evaluation with simultaneous scene motion, source-camera motion, and independent target-view changes.
    }
    \label{fig:syncmotion_dataset}
\end{figure}

Training and evaluating video retaking in highly dynamic scenes requires synchronized observations of the same event from moving cameras, together with camera calibration.
Multi-Cam Video~\cite{bai2025recammaster} mainly features localized character motion, while the driving sequences in GCD~\cite{van2024gcd} use camera configurations fixed relative to the ego vehicle.
These settings provide limited coverage of sustained subject motion combined with changing camera viewpoints relative to the subject.
We therefore construct SyncMotion, a synthetic multi-view dataset collected in an open-world video game, as illustrated in~\cref{fig:syncmotion_dataset}.
It captures pedestrian motion and high-speed driving from synchronized moving cameras with diverse trajectories.

We capture diverse moving vehicles and pedestrians together with the surrounding traffic and scene activity, across varied environments, lighting, and weather conditions.
Each event is recorded by three cameras tracking the same moving subject.
Two maintain fixed viewpoints relative to the subject, while the third changes its viewpoint during the sequence.
Across events, we collect diverse tracking trajectories and viewing configurations.
We provide camera intrinsics and per-frame camera-to-world poses for all views, enabling the computation of source--target relative transformations.

SyncMotion contains 14,136 events, including 5,326 pedestrian events and 8,810 vehicle events, yielding 42,408 calibrated videos.
Each video contains 81 frames at 15 fps with a resolution of $1920\times1080$.
The three views of each event support six directed source--target
pairs, yielding 84,816 possible directed pairs across the full dataset.
Further collection details, camera configurations, and dataset
statistics are provided in the supplementary material.

\section{Experiments}
\label{sec:exp}

\begin{table*}[t]
    \centering
    \scriptsize
    \setlength{\tabcolsep}{1.5pt}
    \renewcommand{\arraystretch}{1.08}
    \resizebox{\textwidth}{!}{%
    \begin{tabular}{@{}l*{8}{c}@{\hspace{8pt}}*{9}{c}@{}}
        \toprule
        & \multicolumn{8}{c}{Overall performance}
        & \multicolumn{3}{c}{Short}
        & \multicolumn{3}{c}{Medium}
        & \multicolumn{3}{c}{Long} \\
        \cmidrule(lr){2-9}
        \cmidrule(lr){10-12}
        \cmidrule(lr){13-15}
        \cmidrule(lr){16-18}

        Method
        & PSNR$\uparrow$
        & SSIM$\uparrow$
        & LPIPS$\downarrow$
        & \shortstack{RotErr\\($^\circ$)}$\downarrow$
        & TransErr$\downarrow$
        & \shortstack{Mat.\ Pix.\\(K)}$\uparrow$
        & MEt3R$\downarrow$
        & \shortstack{MEt3R Cov.\\(\%)}$\uparrow$
        & LPIPS$\downarrow$
        & \shortstack{RotErr\\($^\circ$)}$\downarrow$
        & \shortstack{Mat.\ Pix.\\(K)}$\uparrow$
        & LPIPS$\downarrow$
        & \shortstack{RotErr\\($^\circ$)}$\downarrow$
        & \shortstack{Mat.\ Pix.\\(K)}$\uparrow$
        & LPIPS$\downarrow$
        & \shortstack{RotErr\\($^\circ$)}$\downarrow$
        & \shortstack{Mat.\ Pix.\\(K)}$\uparrow$ \\
        \midrule
        ReCamMaster & 13.58 & 0.366 & 0.709 & 29.71 & 0.349 & 154.48 & \textbf{0.4878} & 61.11 & 0.586 & 15.89 & \textbf{317.31} & 0.703 & 31.30 & 137.73 & 0.842 & 42.37 & 3.46 \\
        ReDirector & 13.03 & 0.296 & 0.724 & 32.62 & 0.337 & 63.27 & 0.5546 & 41.72 & 0.602 & 9.94 & 128.67 & 0.724 & 28.89 & 56.30 & 0.849 & 59.72 & 2.86 \\
        TrajectoryCrafter & 13.35 & 0.364 & 0.668 & 15.60 & 0.242 & 155.38 & 0.5983 & 69.33 & 0.630 & 9.32 & 214.18 & 0.674 & 18.72 & \underline{166.01} & 0.701 & \underline{18.95} & \underline{84.18} \\
        CogNVS & 14.77 & \underline{0.438} & 0.665 & \underline{14.46} & 0.208 & 84.26 & 0.5815 & 76.50 & 0.657 & 7.10 & 106.60 & 0.660 & 14.64 & 89.87 & 0.679 & 21.87 & 55.63 \\
        InfCam & 13.78 & 0.353 & 0.691 & 21.54 & 0.310 & 114.54 & 0.5647 & 63.78 & 0.591 & \underline{6.67} & 222.58 & 0.691 & 17.23 & 112.68 & 0.792 & 41.18 & 5.07 \\
        \midrule
        ReCamMaster-FT & 15.05 & 0.363 & 0.593 & 16.43 & \underline{0.195} & \underline{162.94} & 0.5473 & \underline{83.17} & 0.560 & 9.53 & 256.87 & 0.596 & 14.26 & 164.83 & \underline{0.624} & 25.70 & 64.28 \\
        ReDirector-FT & \underline{15.11} & 0.377 & \underline{0.576} & 14.76 & 0.203 & 113.22 & 0.5372 & 68.28 & \underline{0.513} & 6.84 & 203.31 & \underline{0.565} & \underline{13.22} & 114.92 & 0.652 & 24.47 & 18.69 \\
        \midrule
        \textbf{SwiftCam (ours)} & \textbf{17.61} & \textbf{0.446} & \textbf{0.479} & \textbf{9.52} & \textbf{0.126} & \textbf{200.61} & \underline{0.5297} & \textbf{89.22} & \textbf{0.447} & \textbf{4.19} & \underline{272.28} & \textbf{0.476} & \textbf{7.49} & \textbf{208.37} & \textbf{0.514} & \textbf{17.03} & \textbf{119.00} \\
\bottomrule
    \end{tabular}%
    }
    \caption{
        \textbf{Quantitative comparison on SyncMotion.}
        We report overall performance on the left and results
        for three scene-motion groups on the right.
        The groups (Short, Medium, and Long) are defined by
        the source camera's cumulative travel distance.
        Best and second-best results are shown in bold
        and underlined, respectively.
    }
    \label{tab:syncmotion_comparison}
\end{table*}

\subsection{Experimental Setup}
\label{sec:exp_setup}

\noindent\textbf{Implementation Details.}
We build SwiftCam on the Wan2.1-T2V-1.3B model~\cite{wan2025wan} and train only the added frame-wise attention layers.
We set the patch-projective subspace of P$^2$-RoPE to 32 dimensions per attention head.
The model is trained on Multi-Cam Video~\cite{bai2025recammaster} for 5K steps and is adapted on SyncMotion for another 10K steps.
Both stages use AdamW with a learning rate of $1\times10^{-4}$ and a global batch size of 16 on eight NVIDIA A100 GPUs.
All clips contain 81 frames at a resolution of $480\times832$.

\noindent\textbf{Baselines.}
We compare SwiftCam with five video retaking methods.
ReCamMaster~\cite{bai2025recammaster} and ReDirector~\cite{park2026redirector} directly generate video retakes conditioned on the source video and target camera trajectory.
TrajectoryCrafter~\cite{yu2025trajectorycrafter}, CogNVS~\cite{chen2025cognvs}, and InfCam~\cite{kim2025infcam} instead introduce explicit geometric guidance.
We use the official checkpoints of all methods and additionally fine-tune ReCamMaster and ReDirector on SyncMotion.
We refer to the fine-tuned models as ReCamMaster-FT and ReDirector-FT, respectively.
Baseline configurations are provided in the supplementary material.

\noindent\textbf{Evaluation Protocol.}
We hold out 50 pedestrian and 50 vehicle events from SyncMotion and use the remaining 14,036 events for training.
All views of an event belong to the same split.
For each held-out event, we randomly select two of the six directed source--target view pairs, yielding 200 evaluation pairs.

We evaluate visual quality, camera accuracy, and cross-view consistency.
For visual quality, we measure PSNR, SSIM, and LPIPS against the ground-truth target videos.
For camera accuracy, we estimate the generated camera trajectories using ViPE~\cite{huang2025vipe} and report rotation and translation errors (RotErr and TransErr) against the specified target trajectories.
RotErr is measured in degrees, while TransErr is a dimensionless translation error computed after scale alignment and normalization by the target trajectory extent.
For cross-view consistency, we compare source and generated frames at the same timestamp.
Following~\cite{bai2025recammaster}, we report the number of high-confidence pixel correspondences identified by GIM~\cite{xuelun2024gim} as Mat.\ Pix.
We also use MEt3R~\cite{asim2025met3r} to measure feature consistency through 3D reprojection.
We compute MEt3R over frames with valid overlap and report their percentage as MEt3R coverage (MEt3R Cov.).
Videos with no valid overlap are excluded from the MEt3R average rather than assigned zero error.

We further build a real-world video set from DAVIS~\cite{pont2017davis} to assess generalization to real-world inputs.
For visual quality evaluation on this set, we report Aesthetic Quality and Imaging Quality from VBench~\cite{huang2024vbench}.

\subsection{Comparison with Existing Methods}
\label{sec:comparison}

\begin{figure}[t]
    \centering
    \includegraphics[width=\columnwidth]{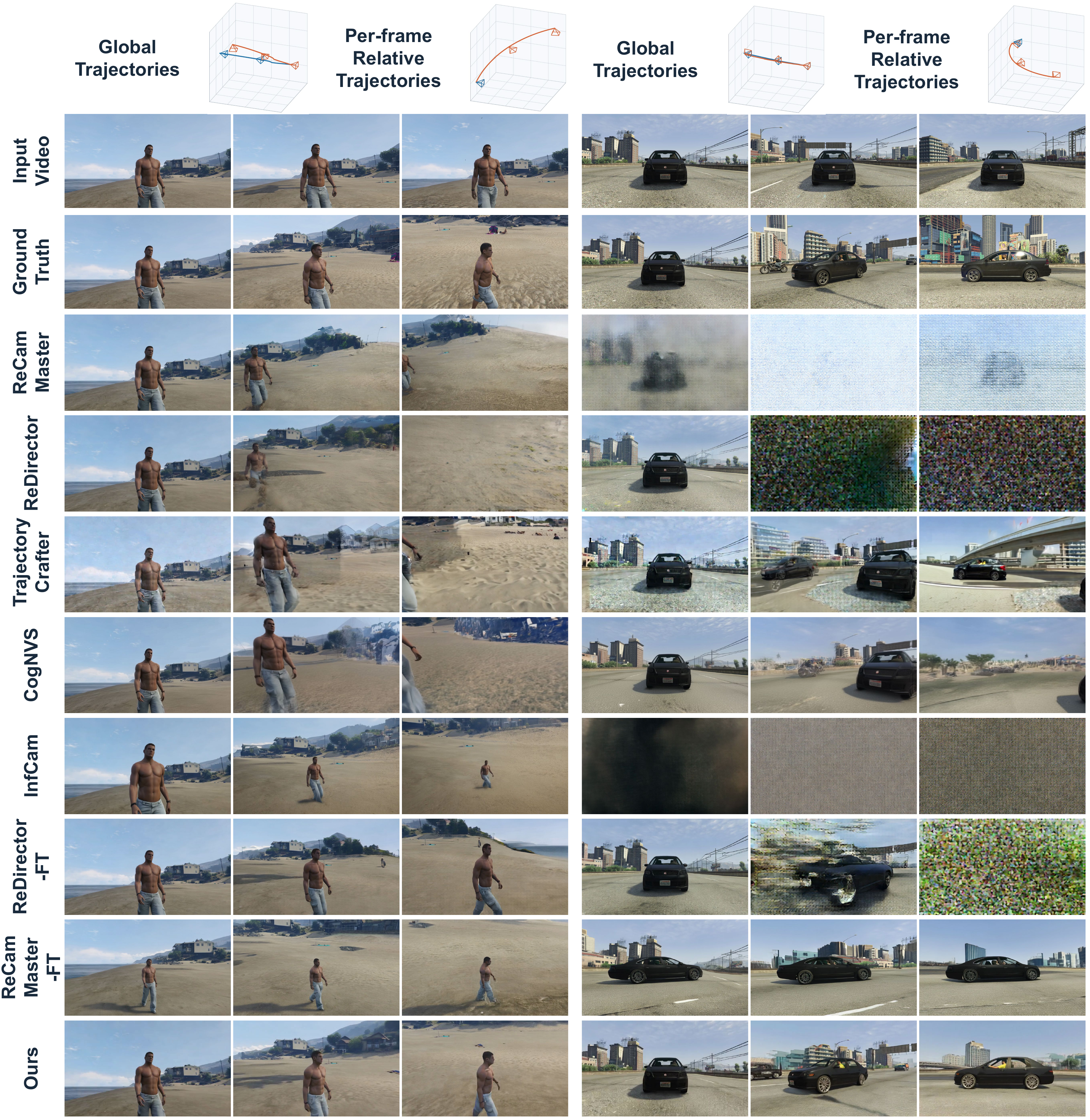}
    \caption{
        \textbf{Qualitative comparison on SyncMotion.}
        We show a pedestrian sequence (left) and a vehicle sequence (right) at three timestamps, together with their global and frame-wise relative camera trajectories.
    }
    \label{fig:syncmotion_qualitative}
\end{figure}

\begin{table}[!t]
\centering
\begin{minipage}{\columnwidth}
    \centering

    {%
    \scriptsize
    \setlength{\tabcolsep}{1.5pt}
    \renewcommand{\arraystretch}{1.08}
    \resizebox{\linewidth}{!}{%
        \begin{tabular}{@{}lccccccc@{}}
        \toprule
        Method
        & \shortstack{Aesthetic\\Quality}$\uparrow$
        & \shortstack{Imaging\\Quality}$\uparrow$
        & \shortstack{RotErr\\($^\circ$)}$\downarrow$
        & TransErr$\downarrow$
        & \shortstack{Mat.\ Pix.\\(K)}$\uparrow$
        & MEt3R$\downarrow$
        & \shortstack{MEt3R Cov.\\(\%)}$\uparrow$ \\
        \midrule

        ReCamMaster
        & \underline{0.4968} & \textbf{0.6405}
        & 3.2345 & 0.1388
        & 559.652 & 0.2560 & 99.895 \\

        ReDirector
        & \textbf{0.4983} & 0.6276
        & 2.2542 & \underline{0.1228}
        & 569.308 & 0.2572 & \underline{99.914} \\

        TrajectoryCrafter
        & 0.4927 & 0.6291
        & 2.6619 & \textbf{0.1130}
        & \textbf{632.912} & \textbf{0.2254} & \textbf{100.000} \\

        CogNVS
        & 0.4839 & 0.6053
        & 2.3188 & 0.1510
        & 436.518 & 0.2585 & \textbf{100.000} \\

        InfCam
        & 0.4944 & 0.6291
        & \textbf{1.8905} & 0.1654
        & 593.236 & 0.2398 & \textbf{100.000} \\

        \midrule
        \textbf{SwiftCam (ours)}
        & 0.4919 & \underline{0.6324}
        & \underline{2.1743} & 0.1237
        & \underline{609.580} & \underline{0.2378} & \textbf{100.000} \\

        \bottomrule
        \end{tabular}%
    }
    }

    \caption{
    \textbf{Quantitative comparison on DAVIS.}
    Best and second-best results are shown in bold and underlined, respectively.
    }
    \label{tab:davis_comparison}

    \medskip

    \includegraphics[width=\columnwidth]{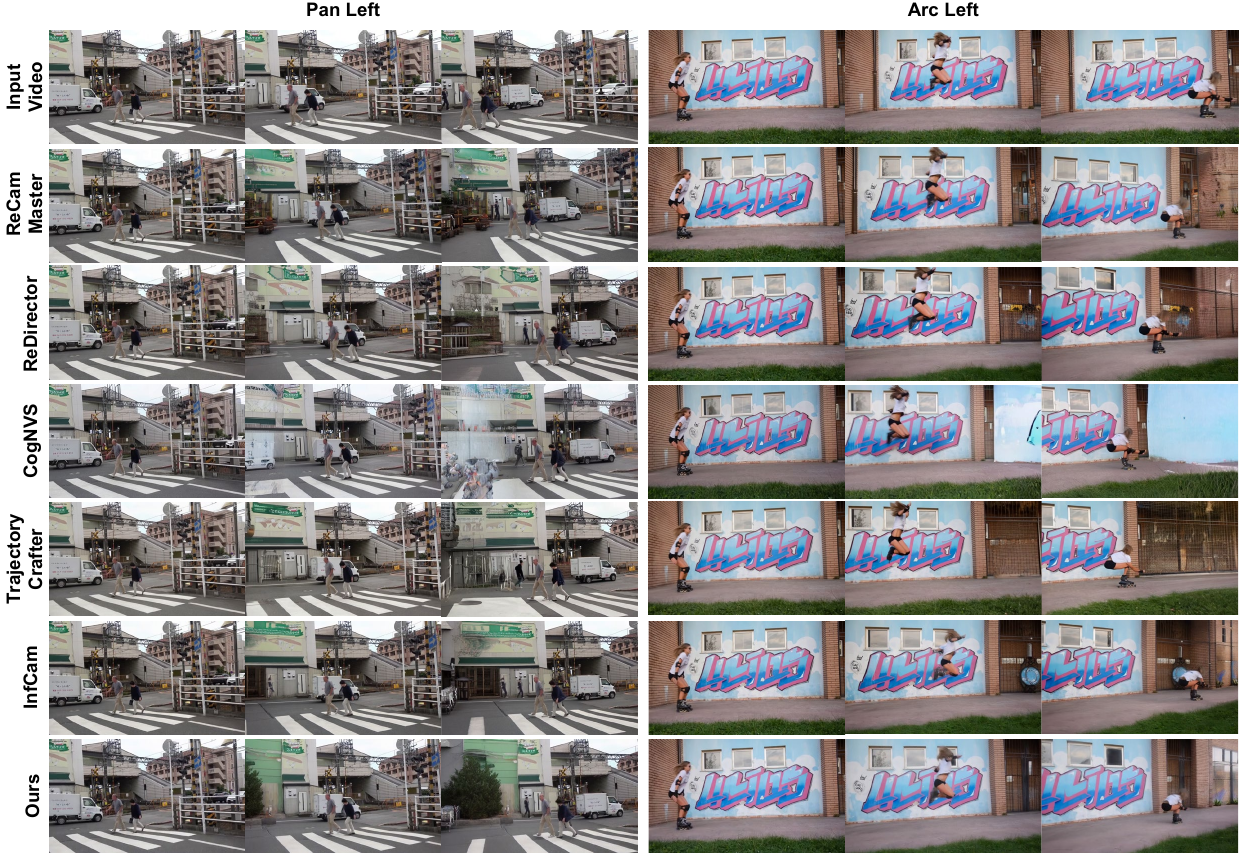}
    \captionof{figure}{
    \textbf{Qualitative comparison on real-world videos from DAVIS.}
    We compare viewpoint changes and the preservation of subject appearance and motion.
    }
    \label{fig:davis_qualitative}

\end{minipage}
\end{table}

\noindent\textbf{Overall Performance on SyncMotion.}
\Cref{tab:syncmotion_comparison} reports the results on 200 evaluation pairs.
SwiftCam achieves the best visual quality and camera accuracy, along with the highest Mat.\ Pix.\ and MEt3R coverage.
ReCamMaster and ReDirector exhibit large camera errors and relatively low coverage in these highly dynamic scenes.
Geometry-assisted methods reduce camera errors compared with these two methods, but remain less accurate than SwiftCam.
SwiftCam also combines a low MEt3R error (0.5297) with the highest valid-overlap coverage (89.22\%), supporting cross-view consistency across a larger fraction of evaluated frames.
The advantage persists against the fine-tuned baselines.
SwiftCam achieves higher PSNR and SSIM, lower LPIPS and camera errors, and stronger cross-view correspondence than both ReCamMaster-FT and ReDirector-FT.
SwiftCam thus retains its advantage after baseline adaptation, jointly improving viewpoint accuracy and source-content preservation.

\noindent\textbf{Performance Across Scene Motion Levels.}
We further examine how performance varies with the extent of scene motion in the source videos.
We group events into Short, Medium, and Long according to the source camera's cumulative travel distance.
In~\cref{tab:syncmotion_comparison}, ReCamMaster, ReDirector, and InfCam show pronounced degradation in perceptual quality and cross-view correspondence as motion increases, with fewer than 6K matched pixels remaining in Long.
SwiftCam achieves the lowest LPIPS and RotErr and the highest Mat.\ Pix.\ in Long, with 17.6\% lower LPIPS and 41.4\% more matched pixels than the respective strongest baselines (0.514 vs.\ 0.624 and 119.00K vs.\ 84.18K).
It also achieves the lowest LPIPS and RotErr in all three motion groups, demonstrating accurate and visually faithful retaking across a broad range of source-camera travel distances.
The strong correspondence preserved in Long directly supports our goal of retaking videos with substantial scene motion.

\noindent\textbf{Qualitative Results.}
\Cref{fig:syncmotion_qualitative} compares pedestrian and vehicle examples, together with their camera trajectories.
The source and target trajectories largely overlap when referenced to the first source frame, whereas the per-frame representation makes the relative viewpoint changes easier to discern.
SwiftCam more closely matches the target view in the pedestrian example, and its advantage becomes more pronounced in the vehicle example.
Several baselines exhibit severe visual artifacts and structural distortions in the latter, while SwiftCam preserves coherent scene structure and the intended viewpoint, demonstrating stronger performance in this challenging dynamic scene.

\begin{table}[!t]
\centering
\begin{minipage}{\columnwidth}
    \centering

    {%
    \scriptsize
    \setlength{\tabcolsep}{1.5pt}
    \renewcommand{\arraystretch}{1.08}
    \resizebox{\columnwidth}{!}{%
        \begin{tabular}{@{}lcccccccc@{}}
        \toprule
        Variant
        & PSNR$\uparrow$
        & SSIM$\uparrow$
        & LPIPS$\downarrow$
        & \shortstack{RotErr\\($^\circ$)}$\downarrow$
        & TransErr$\downarrow$
        & \shortstack{Mat.\ Pix.\\(K)}$\uparrow$
        & MEt3R$\downarrow$
        & \shortstack{MEt3R Cov.\\(\%)}$\uparrow$ \\
        \midrule
        PRoPE & 15.69 & 0.407 & 0.574 & 13.54 & 0.158 & 78.74 & 0.5741 & 84.72 \\
        RelRay & 15.96 & 0.412 & 0.555 & 13.40 & 0.161 & 95.58 & 0.5649 & 82.28 \\
        ReRoPE & 15.83 & 0.421 & 0.564 & 13.64 & 0.159 & 142.30 & 0.5602 & 86.67 \\
        \midrule
        P$^2$-RoPE (Q/K only) & \underline{16.20} & \underline{0.425} & \underline{0.553} & \underline{13.01} & \underline{0.153} & \underline{143.29} & \textbf{0.5470} & \underline{87.33} \\
        \textbf{P$^2$-RoPE (full)} & \textbf{16.28} & \textbf{0.427} & \textbf{0.546} & \textbf{11.09} & \textbf{0.144} & \textbf{150.74} & \underline{0.5471} & \textbf{89.33} \\
        \bottomrule
        \end{tabular}%
    }
    }
    \caption{
    \textbf{Ablation studies of camera RoPE and projective value aggregation.}
    The Q/K-only variant removes the projective transformations from values and attention outputs while retaining them for queries and keys.
    Best and second-best results are shown in bold and underlined, respectively.
    }
    \label{tab:ablation_comparison}

    \medskip

    \includegraphics[width=\columnwidth]{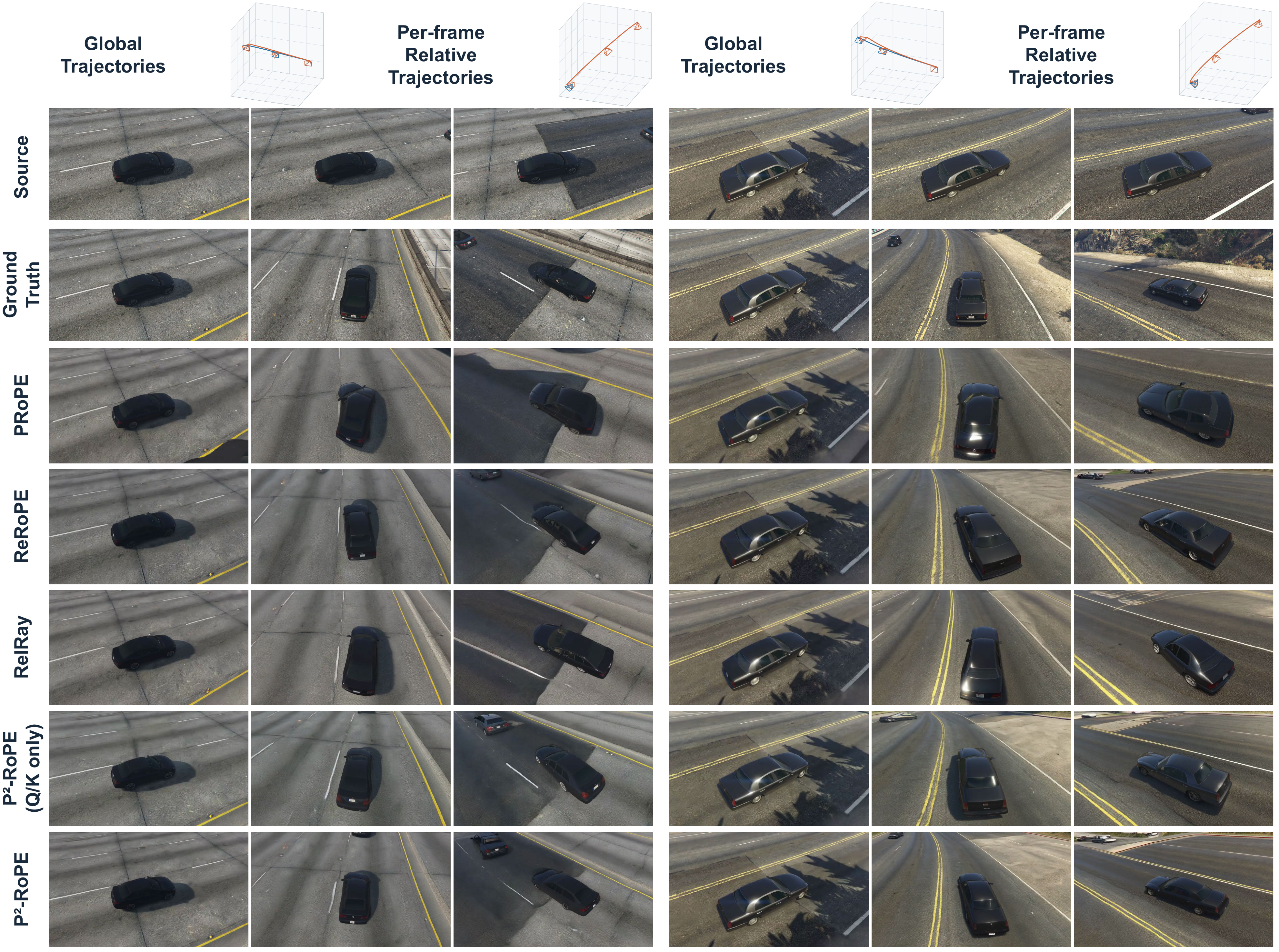}

    \captionof{figure}{
    \textbf{Qualitative comparison of camera encoding variants.}
    Two car sequences are shown at three timestamps, together with the source videos, ground-truth target views, and camera trajectories.
    }
    \label{fig:ablation_qualitative}

\end{minipage}
\end{table}

\noindent\textbf{Generalization to Real-World Videos.}
We further evaluate SwiftCam on a real-world video set constructed from DAVIS.
In~\cref{tab:davis_comparison}, SwiftCam ranks second in Imaging Quality, RotErr, Mat.\ Pix., and MEt3R, showing competitive performance across visual quality, camera accuracy, and cross-view consistency.
In~\cref{fig:davis_qualitative}, SwiftCam produces coherent viewpoint changes while preserving subject appearance and motion, demonstrating generalization from synthetic data to real-world videos.

\subsection{Ablation Studies}
\label{sec:ablation}

\noindent\textbf{Effect of P$^2$-RoPE.}
To reduce training costs, all ablation variants are trained directly on SyncMotion for 5K steps, without Multi-Cam Video pretraining.
We compare P$^2$-RoPE with PRoPE~\cite{li2025prope}, RelRay~\cite{zhang2026ucpe}, and ReRoPE~\cite{li2026rerope} within the same SwiftCam architecture.
As shown in~\cref{tab:ablation_comparison}, P$^2$-RoPE improves visual quality, camera accuracy, and cross-view consistency over all three alternatives.
Compared with ReRoPE, it reduces RotErr from 13.64$^\circ$ to 11.09$^\circ$ and increases MEt3R coverage from 86.67\% to 89.33\%, alongside higher PSNR and SSIM and lower LPIPS.
The two car examples in~\cref{fig:ablation_qualitative} show differences in vehicle orientation and background layout across encodings, illustrating that visually plausible outputs can still depart from the target geometry.
The joint gains in camera accuracy and source--target correspondence support patch-local projective geometry for more faithful cross-view generation.

\noindent\textbf{Effect of Projective Value Aggregation.}
We further compare the full P$^2$-RoPE with a Q/K-only variant, which removes the projective transformations from values and attention outputs while retaining them for queries and keys.
As shown in~\cref{tab:ablation_comparison}, the full model provides modest gains in visual quality and reduces RotErr from 13.01$^\circ$ to 11.09$^\circ$ and TransErr from 0.153 to 0.144.
It also increases Mat.\ Pix.\ and raises coverage from 87.33\% to 89.33\%, while MEt3R remains nearly unchanged.
The clearer gains in camera accuracy and coverage suggest that projective value aggregation helps preserve the intended cross-view geometry beyond the benefits of Q/K matching alone.

\subsection{Streaming Retaking}
\label{sec:streaming_exp}

\begin{table}[t]
    \centering
    \small
    \setlength{\tabcolsep}{4pt}
    \renewcommand{\arraystretch}{1.08}
    \resizebox{\columnwidth}{!}{%
    \begin{tabular}{@{}lccc@{}}
        \toprule
        Metric
        & \shortstack{Bidirectional}
        & \shortstack{Multi-step\\causal}
        & \shortstack{Four-step\\causal} \\
        \midrule
        \multicolumn{4}{@{}l}{\textit{Efficiency}} \\
        FPS$\uparrow$ & 0.693 & 0.792 & \textbf{5.579} \\
        \shortstack[l]{First-chunk\\latency (s)$\downarrow$} & 116.95 & 11.97 & \textbf{2.80} \\
        Peak memory (GiB)$\downarrow$ & \textbf{18.35} & 40.84 & 29.40 \\
        \midrule
        \multicolumn{4}{@{}l}{\textit{Visual quality}} \\
        PSNR$\uparrow$ & \textbf{17.61} & 17.37 & 16.98 \\
        LPIPS$\downarrow$ & \textbf{0.479} & 0.503 & 0.489 \\
        \midrule
        \multicolumn{4}{@{}l}{\textit{Camera accuracy}} \\
        RotErr ($^\circ$)$\downarrow$ & \textbf{9.52} & 11.08 & 10.24 \\
        TransErr$\downarrow$ & \textbf{0.126} & 0.131 & 0.129 \\
        \midrule
        \multicolumn{4}{@{}l}{\textit{Cross-view consistency}} \\
        Mat.\ Pix.\ (K)$\uparrow$ & 200.61 & 174.03 & \textbf{201.46} \\
        MEt3R$\downarrow$ & 0.5297 & 0.5376 & \textbf{0.5234} \\
        MEt3R Cov.\ (\%)$\uparrow$ & \textbf{89.22} & 86.83 & 89.11 \\
        \bottomrule
    \end{tabular}%
    }
    \caption{
        \textbf{Efficiency and quality across streaming adaptation stages.}
        We compare bidirectional SwiftCam with the multi-step causal model after Stage~1 and the four-step causal model after Stage~2.
        Both causal variants generate video in chunks.
        FPS measures end-to-end throughput, and first-chunk latency measures time until the first nine decoded frames are available.
        Memory denotes peak allocated GPU memory.
        Best values are shown in bold.
    }
    \label{tab:streaming_retaking}
\end{table}

We compare bidirectional SwiftCam with its two causal variants to assess whether transferring frame-wise cross-view modules to frozen causal backbones enables faster retaking while preserving synchronization.
Results are averaged over the same 200 SyncMotion evaluation pairs.
Efficiency is measured on a single NVIDIA RTX PRO 6000 Blackwell Server Edition GPU with batch size one and BF16 precision.

As shown in~\cref{tab:streaming_retaking}, Stage~1 reduces first-chunk latency from 116.95\,s to 11.97\,s through chunk-wise generation, with a modest throughput gain.
Stage~2 further reduces first-chunk latency to 2.80\,s and increases throughput to 5.579 FPS, yielding an $8.05\times$ speedup over bidirectional SwiftCam.

The four-step model largely preserves the visual quality of bidirectional SwiftCam, with LPIPS remaining close to the bidirectional baseline (0.489 vs.\ 0.479).
Camera accuracy and cross-view consistency are also maintained at comparable levels.
In particular, it achieves 201.46K matched pixels and 89.11\% MEt3R coverage, compared with 200.61K and 89.22\% for the bidirectional model.
These results support separating frame-wise cross-view interaction from backbone temporal modeling: the learned modules remain effective on frozen causal backbones, enabling substantially faster chunk-wise retaking while largely preserving visual quality and source--target synchronization.

\section{Conclusion}
\label{sec:concl}

We presented SwiftCam, a camera-controlled video retaking framework for highly dynamic scenes with moving cameras.
SwiftCam expresses target viewpoints relative to synchronized source cameras and introduces P$^2$-RoPE to incorporate patch-local projective geometry into frame-wise attention matching and value aggregation.
We also introduced SyncMotion for training and evaluating video retaking with dynamic subjects and moving cameras.
Experiments demonstrate the effectiveness of SwiftCam in visual quality, camera control, and cross-view consistency.
Through two-stage adaptation, we further extend the framework to a few-step causal backbone for chunk-wise streaming retaking.
However, SwiftCam still has several limitations.
It works best with smoothly moving source cameras.
Since target viewpoints are specified relative to the source camera at each frame, source-camera jitter can carry over to the generated video even when the relative control is smooth.
Our current framework does not explicitly compensate for this motion, which limits its ability to produce stable retakes from shaky inputs.

\section*{LLM Usage Statement}
OpenAI Codex was used under author direction to assist with literature review, research and experiment planning, manuscript drafting and editing, figure design, and code development.
The authors take full responsibility for the submitted content.

{
    \small
    \bibliographystyle{ieeenat_fullname}
    \bibliography{main}

\begin{thebibliography}{29}
\providecommand{\natexlab}[1]{#1}
\providecommand{\url}[1]{\texttt{#1}}
\expandafter\ifx\csname urlstyle\endcsname\relax
  \providecommand{\doi}[1]{doi: #1}\else
  \providecommand{\doi}{doi: \begingroup \urlstyle{rm}\Url}\fi

\bibitem[Asim et~al.(2025)Asim, Wewer, Wimmer, Schiele, and Lenssen]{asim2025met3r}
Mohammad Asim, Christopher Wewer, Thomas Wimmer, Bernt Schiele, and Jan~Eric Lenssen.
\newblock {MEt3R}: Measuring multi-view consistency in generated images.
\newblock In \emph{CVPR}, pages 6034--6044, 2025.

\bibitem[Bahmani et~al.(2025)Bahmani, Skorokhodov, Qian, Siarohin, Menapace, Tagliasacchi, Lindell, and Tulyakov]{bahmani2025ac3d}
Sherwin Bahmani, Ivan Skorokhodov, Guocheng Qian, Aliaksandr Siarohin, Willi Menapace, Andrea Tagliasacchi, David~B Lindell, and Sergey Tulyakov.
\newblock {AC3D}: Analyzing and improving {3D} camera control in video diffusion transformers.
\newblock In \emph{CVPR}, pages 22875--22889, 2025.

\bibitem[Bai et~al.(2025{\natexlab{a}})Bai, Xia, Fu, Wang, Mu, Cao, Liu, Hu, Bai, Wan, et~al.]{bai2025recammaster}
Jianhong Bai, Menghan Xia, Xiao Fu, Xintao Wang, Lianrui Mu, Jinwen Cao, Zuozhu Liu, Haoji Hu, Xiang Bai, Pengfei Wan, et~al.
\newblock {ReCamMaster}: Camera-controlled generative rendering from a single video.
\newblock In \emph{ICCV}, pages 14834--14844, 2025{\natexlab{a}}.

\bibitem[Bai et~al.(2025{\natexlab{b}})Bai, Xia, Wang, Yuan, Liu, Hu, Wan, and Zhang]{bai2025syncammaster}
Jianhong Bai, Menghan Xia, Xintao Wang, Ziyang Yuan, Zuozhu Liu, Haoji Hu, Pengfei Wan, and Di Zhang.
\newblock {SynCamMaster}: Synchronizing multi-camera video generation from diverse viewpoints.
\newblock In \emph{ICLR}, pages 58038--58060, 2025{\natexlab{b}}.

\bibitem[Benthin and Wald(2009)]{benthin2009efficient}
Carsten Benthin and Ingo Wald.
\newblock Efficient ray traced soft shadows using multi-frusta tracing.
\newblock In \emph{Proceedings of the Conference on High Performance Graphics 2009}, pages 135--144, 2009.

\bibitem[Blattmann et~al.(2023)Blattmann, Dockhorn, Kulal, Mendelevitch, Kilian, Lorenz, Levi, English, Voleti, Letts, et~al.]{blattmann2023stable}
Andreas Blattmann, Tim Dockhorn, Sumith Kulal, Daniel Mendelevitch, Maciej Kilian, Dominik Lorenz, Yam Levi, Zion English, Vikram Voleti, Adam Letts, et~al.
\newblock {Stable Video Diffusion}: Scaling latent video diffusion models to large datasets.
\newblock \emph{arXiv preprint arXiv:2311.15127}, 2023.

\bibitem[Chen et~al.(2025{\natexlab{a}})Chen, Khurana, and Ramanan]{chen2025cognvs}
Kaihua Chen, Tarasha Khurana, and Deva Ramanan.
\newblock Reconstruct, inpaint, test-time finetune: Dynamic novel-view synthesis from monocular videos.
\newblock In \emph{NeurIPS}, pages 47723--47753, 2025{\natexlab{a}}.

\bibitem[Chen et~al.(2025{\natexlab{b}})Chen, Ye, Fan, Chen, Zhang, Liu, Wang, Zhang, and Liu]{chen2025postcam}
Yipeng Chen, Zhichao Ye, Zhenzhou Fan, Xinyu Chen, Xiaoyu Zhang, Jialin Liu, Nan Wang, Guofeng Zhang, and Haomin Liu.
\newblock {PostCam}: Camera-controllable novel-view video generation with query-shared cross-attention.
\newblock \emph{arXiv preprint arXiv:2511.17185}, 2025{\natexlab{b}}.

\bibitem[Hartley and Zisserman(2003)]{hartley2003multiple}
Richard Hartley and Andrew Zisserman.
\newblock \emph{Multiple view geometry in computer vision}.
\newblock {Cambridge University Press}, 2003.

\bibitem[He et~al.(2025)He, Xu, Guo, Wetzstein, Dai, Li, and Yang]{he2025cameractrl}
Hao He, Yinghao Xu, Yuwei Guo, Gordon Wetzstein, Bo Dai, Hongsheng Li, and Ceyuan Yang.
\newblock {CameraCtrl}: Enabling camera control for video diffusion models.
\newblock In \emph{ICLR}, 2025.

\bibitem[Ho et~al.(2022)Ho, Salimans, Gritsenko, Chan, Norouzi, and Fleet]{ho2022video}
Jonathan Ho, Tim Salimans, Alexey~A Gritsenko, William Chan, Mohammad Norouzi, and David~J Fleet.
\newblock Video diffusion models.
\newblock In \emph{NeurIPS}, 2022.

\bibitem[Huang et~al.(2025)Huang, Zhou, Rabeti, Korovko, Ling, Ren, Shen, Gao, Slepichev, Lin, Ren, Xie, Biswas, Leal-Taixe, and Fidler]{huang2025vipe}
Jiahui Huang, Qunjie Zhou, Hesam Rabeti, Aleksandr Korovko, Huan Ling, Xuanchi Ren, Tianchang Shen, Jun Gao, Dmitry Slepichev, Chen-Hsuan Lin, Jiawei Ren, Kevin Xie, Joydeep Biswas, Laura Leal-Taixe, and Sanja Fidler.
\newblock {ViPE}: Video pose engine for {3D} geometric perception.
\newblock \emph{arXiv preprint arXiv:2508.10934}, 2025.

\bibitem[Huang et~al.(2024)Huang, He, Yu, Zhang, Si, Jiang, Zhang, Wu, Jin, Chanpaisit, et~al.]{huang2024vbench}
Ziqi Huang, Yinan He, Jiashuo Yu, Fan Zhang, Chenyang Si, Yuming Jiang, Yuanhan Zhang, Tianxing Wu, Qingyang Jin, Nattapol Chanpaisit, et~al.
\newblock {VBench}: Comprehensive benchmark suite for video generative models.
\newblock In \emph{CVPR}, pages 21807--21818, 2024.

\bibitem[Kim et~al.(2026)Kim, Kim, Jin, Hyung, and Choo]{kim2025infcam}
Min-Jung Kim, Jeongho Kim, Hoiyeong Jin, Junha Hyung, and Jaegul Choo.
\newblock Infinite-homography as robust conditioning for camera-controlled video generation.
\newblock In \emph{ECCV}, pages 201--216, 2026.

\bibitem[Li et~al.(2026)Li, Yang, Shao, Zhou, Schwarz, and Liao]{li2026rerope}
Chunyang Li, Yuanbo Yang, Jiahao Shao, Hongyu Zhou, Katja Schwarz, and Yiyi Liao.
\newblock {ReRoPE}: Repurposing {RoPE} for relative camera control.
\newblock In \emph{SIGGRAPH}, 2026.

\bibitem[Li et~al.(2025)Li, Yi, Liu, Gao, Ma, and Kanazawa]{li2025prope}
Ruilong Li, Brent Yi, Junchen Liu, Hang Gao, Yi Ma, and Angjoo Kanazawa.
\newblock Cameras as relative positional encoding.
\newblock In \emph{NeurIPS}, pages 15984--16009. Curran Associates, Inc., 2025.

\bibitem[Park et~al.(2026)Park, Kim, Chung, and Ye]{park2026redirector}
Byeongjun Park, Byung-Hoon Kim, Hyungjin Chung, and Jong~Chul Ye.
\newblock {ReDirector}: Creating any-length video retakes with rotary camera encoding.
\newblock In \emph{CVPR}, pages 11163--11173, 2026.

\bibitem[Pont-Tuset et~al.(2017)Pont-Tuset, Perazzi, Caelles, Arbel{\'a}ez, Sorkine-Hornung, and Van~Gool]{pont2017davis}
Jordi Pont-Tuset, Federico Perazzi, Sergi Caelles, Pablo Arbel{\'a}ez, Alex Sorkine-Hornung, and Luc Van~Gool.
\newblock The 2017 {DAVIS} challenge on video object segmentation.
\newblock \emph{arXiv preprint arXiv:1704.00675}, 2017.

\bibitem[Shen et~al.(2024)Shen, Cai, Yin, Müller, Li, Wang, Chen, and Wang]{xuelun2024gim}
Xuelun Shen, Zhipeng Cai, Wei Yin, Matthias Müller, Zijun Li, Kaixuan Wang, Xiaozhi Chen, and Cheng Wang.
\newblock {GIM}: Learning generalizable image matcher from internet videos.
\newblock In \emph{ICLR}, 2024.

\bibitem[Singer et~al.(2023)Singer, Polyak, Hayes, Yin, An, Zhang, Hu, Yang, Ashual, Gafni, et~al.]{singer2022make}
Uriel Singer, Adam Polyak, Thomas Hayes, Xi Yin, Jie An, Songyang Zhang, Qiyuan Hu, Harry Yang, Oron Ashual, Oran Gafni, et~al.
\newblock {Make-A-Video}: Text-to-video generation without text-video data.
\newblock In \emph{ICLR}, 2023.

\bibitem[Van~Hoorick et~al.(2024)Van~Hoorick, Wu, Ozguroglu, Sargent, Liu, Tokmakov, Dave, Zheng, and Vondrick]{van2024gcd}
Basile Van~Hoorick, Rundi Wu, Ege Ozguroglu, Kyle Sargent, Ruoshi Liu, Pavel Tokmakov, Achal Dave, Changxi Zheng, and Carl Vondrick.
\newblock {Generative Camera Dolly}: Extreme monocular dynamic novel view synthesis.
\newblock In \emph{ECCV}, pages 313--331. Springer, 2024.

\bibitem[Van~Hoorick et~al.(2026)Van~Hoorick, Chen, Iwase, Tokmakov, Irshad, Vasiljevic, Gupta, Cheng, Zakharov, and Guizilini]{van2026anyview}
Basile Van~Hoorick, Dian Chen, Shun Iwase, Pavel Tokmakov, Muhammad~Zubair Irshad, Igor Vasiljevic, Swati Gupta, Fangzhou Cheng, Sergey Zakharov, and Vitor~Campagnolo Guizilini.
\newblock {AnyView}: Synthesizing any novel view in dynamic scenes.
\newblock In \emph{ECCV}, pages 627--645, 2026.

\bibitem[Wan et~al.(2025)Wan, Wang, Ai, Wen, Mao, Xie, Chen, Yu, Zhao, Yang, et~al.]{wan2025wan}
Team Wan, Ang Wang, Baole Ai, Bin Wen, Chaojie Mao, Chen-Wei Xie, Di Chen, Feiwu Yu, Haiming Zhao, Jianxiao Yang, et~al.
\newblock {Wan}: Open and advanced large-scale video generative models.
\newblock \emph{arXiv preprint arXiv:2503.20314}, 2025.

\bibitem[Yang et~al.(2025)Yang, Teng, Zheng, Ding, Huang, Xu, Yang, Hong, Zhang, Feng, et~al.]{yang2025cogvideox}
Zhuoyi Yang, Jiayan Teng, Wendi Zheng, Ming Ding, Shiyu Huang, Jiazheng Xu, Yuanming Yang, Wenyi Hong, Xiaohan Zhang, Guanyu Feng, et~al.
\newblock {CogVideoX}: Text-to-video diffusion models with an expert transformer.
\newblock In \emph{ICLR}, pages 83048--83077, 2025.

\bibitem[Yin et~al.(2024)Yin, Gharbi, Zhang, Shechtman, Durand, Freeman, and Park]{yin2024dmd}
Tianwei Yin, Micha\"el Gharbi, Richard Zhang, Eli Shechtman, Fr\'edo Durand, William~T. Freeman, and Taesung Park.
\newblock One-step diffusion with distribution matching distillation.
\newblock In \emph{CVPR}, pages 6613--6623, 2024.

\bibitem[Yu et~al.(2025)Yu, Hu, Xing, and Shan]{yu2025trajectorycrafter}
Mark Yu, Wenbo Hu, Jinbo Xing, and Ying Shan.
\newblock {TrajectoryCrafter}: Redirecting camera trajectory for monocular videos via diffusion models.
\newblock In \emph{ICCV}, pages 100--111, 2025.

\bibitem[Zhang et~al.(2026)Zhang, Li, Wei, Cao, Gambardella, Phung, and Cai]{zhang2026ucpe}
Cheng Zhang, Boying Li, Meng Wei, Yan-Pei Cao, Camilo Gambardella, Dinh Phung, and Jianfei Cai.
\newblock Unified camera positional encoding for controlled video generation.
\newblock In \emph{CVPR}, pages 38027--38037, 2026.

\bibitem[Zhang et~al.(2025)Zhang, Paiss, Zada, Karnad, Jacobs, Pritch, Mosseri, Shou, Wadhwa, and Ruiz]{zhang2025recapture}
David~Junhao Zhang, Roni Paiss, Shiran Zada, Nikhil Karnad, David~E Jacobs, Yael Pritch, Inbar Mosseri, Mike~Zheng Shou, Neal Wadhwa, and Nataniel Ruiz.
\newblock {ReCapture}: Generative video camera controls for user-provided videos using masked video fine-tuning.
\newblock In \emph{CVPR}, pages 2050--2062, 2025.

\bibitem[Zhu et~al.(2026)Zhu, Zhao, He, Su, Li, and Zhu]{zhao2026causalforcing}
Hongzhou Zhu, Min Zhao, Guande He, Hang Su, Chongxuan Li, and Jun Zhu.
\newblock {Causal Forcing}: Autoregressive diffusion distillation done right for high-quality real-time interactive video generation.
\newblock In \emph{ICML}, pages 168030--168049, 2026.

\end{thebibliography}
}

\clearpage
\maketitlesupplementary

This supplement describes data collection and camera calibration for SyncMotion (\cref{sec:suppl_dataset}), the temporal frequency analysis of P$^2$-RoPE (\cref{sec:supp_rope_frequency}), streaming adaptation details (\cref{sec:supp_swiftcam}), baseline adaptations (\cref{sec:supp_baseline_adaptation}), and evaluation protocols (\cref{sec:supp_evaluation}).

\section{Additional Details of SyncMotion}
\label{sec:suppl_dataset}

SyncMotion captures the motion of pedestrians and vehicles in an open-world simulation environment.
Each event retains the surrounding traffic, pedestrians, road geometry, and background motion from the same simulation state.

\subsection{Dataset Composition}
\label{sec:supp_dataset_overview}

\Cref{tab:syncmotion_summary} summarizes the dataset composition, capture specifications, and evaluation subset.

The dataset contains 14,136 dynamic events, each recorded from three views
tracking the same moving subject. Two maintain fixed viewpoints relative to the subject, while the third varies its relative viewpoint over time.
An event therefore consists of three approximately synchronized videos and their calibrated camera trajectories.
Each video contains 81 frames at 15 fps and a resolution of $1920\times1080$, yielding 42,408 videos in total.
The dataset comprises 5,326 pedestrian events and 8,810 vehicle events.
We use \emph{event} to denote a synchronized three-view group and \emph{video} to denote one view within that group.

Each three-view event supports six directed source--target pairs, giving 84,816 possible pairs across the full dataset. We evaluate on a fixed subset of 50 pedestrian and 50 vehicle events. For each evaluation event, we randomly select two of the six directed source--target view pairs, yielding 200 evaluation pairs.

\begin{table}[t]
    \centering
    \small
    \setlength{\tabcolsep}{4pt}
    \begin{tabular}{lc}
        \toprule
        Property & SyncMotion \\
        \midrule
        Dynamic events &  14,136 \\
        Pedestrian / vehicle events & 5,326 / 8,810 \\
        Cameras per event & 3 \\

        Calibrated videos & 42,408 \\
        Directed pairs per event & 6 \\
        Possible pairs across the dataset & 84,816 \\
        \midrule
        Frames per video & 81 \\
        Frame rate & 15 fps \\
        Capture resolution ($W\!\times\!H$) & $1920\times1080$ \\
        \midrule

        Evaluation events & 100 \\
        Selected pairs per evaluation event & 2 \\
        Evaluation pairs & 200 \\
        \bottomrule
    \end{tabular}
    \caption{Summary of SyncMotion. Each event contains three views of the
    same dynamic scene. The full dataset supports six directed pairs per event. Evaluation uses 100 events, with two directed source--target pairs randomly selected per event.}
    \label{tab:syncmotion_summary}
\end{table}

\subsection{Open-World Event Collection}
\label{sec:supp_event_collection}

We collect SyncMotion in an open-world video game using a custom data collection pipeline.
Through a scripting interface, we read in-game entity states and control virtual cameras to capture multiple views of the same dynamic event.

Moving entities are distributed unevenly across the environment.
We therefore construct an empirical spatial prior over active regions and use it to sample candidate locations for pedestrian and vehicle events. At each location, the
collector selects a valid moving subject from the naturally spawned entities.
The selected subject is not replaced or assigned a new route or animation:
pedestrians retain their generated appearance and walking behavior, vehicles
continue to follow the game traffic system, and surrounding agents remain
active during recording.

To improve diversity, the collection scheduler balances subject type, model
identity, and coarse scene region. The resulting events cover downtown,
residential, highway, beach, industrial, rural, hill, and airport areas. For
each event, the time of day is sampled between 06:00 and 18:00, and the weather
is sampled from \texttt{CLEAR}, \texttt{OVERCAST}, and \texttt{RAIN}. The
selected time and weather remain fixed across all three views.

\subsection{Camera Configuration}
\label{sec:supp_camera_configuration}

We use the same camera sampling procedure for pedestrian and vehicle events.
All cameras track the selected subject and are parameterized by subject-relative yaw, pitch, radius, and vertical field of view.
The radius is normalized by the subject's bounding-sphere radius, allowing similar framing across subjects of different sizes.
Two cameras maintain fixed viewpoints relative to the subject, while a third varies its relative viewpoint over time.
All views use a fixed vertical field of view of $52^\circ$.

For the two fixed-view tracking cameras, we randomly sample yaw from $[0^\circ,360^\circ]$, pitch from $[-15^\circ,60^\circ]$, and normalized radius from $[1.2,2.0]$.
The two viewing directions are constrained to differ by $30^\circ$--$90^\circ$.
The dynamic camera starts from the pose of one of these cameras and moves toward an endpoint sampled from the same ranges, with a viewing direction that differs from its initial viewpoint by $60^\circ$--$90^\circ$.
Yaw, pitch, and radius are linearly interpolated over the 81 frames, with yaw following the shortest angular path.

\subsection{Synchronization and Calibration}
\label{sec:supp_synchronization}

The game engine renders only one active camera at a time and does not provide a
hard snapshot of the complete physics state. We therefore implement logical
multi-view synchronization by minimizing the game time scale, rendering the
three views sequentially at each logical frame, and then advancing the
simulation by approximately $1/15$ s before the next sweep. This procedure
keeps the three views closely aligned, although a small residual state offset
may remain because the underlying simulation is not completely frozen.

For every view and frame, we store the target state, subject-relative camera
parameters, vertical field of view, and calibrated camera-to-world pose. Camera positions are recorded in simulator world coordinates.
Let $W$ and $H$ denote the image width and height in pixels, and $\nu$ the vertical field of view.
We use image coordinates measured in pixels, with the origin at the top-left corner of the image boundary.
Under a pinhole camera model with square pixels, zero skew, and a centered principal point, the intrinsic parameters are
\begin{equation}
    f_x=f_y=\frac{H}{2\tan(\nu/2)},\qquad
    c_x=\frac{W}{2},\qquad
    c_y=\frac{H}{2}.
\end{equation}
The corresponding intrinsic matrix is
\begin{equation}
    K=
    \begin{bmatrix}
        f_x&0&c_x\\
        0&f_y&c_y\\
        0&0&1
    \end{bmatrix}.
\end{equation}

\subsection{Validation and Limitations}
\label{sec:supp_validation_limitations}

A capture is rejected if the selected subject becomes invalid, is lost during recording, or no longer satisfies the motion constraints.
Each accepted event must contain all three 81-frame views and complete per-frame camera metadata.
The event-level metadata records the subject configuration, camera settings, time, weather, and scene region, while the per-frame metadata records the logical frame index, view identifier, target state, camera parameters, absolute camera pose, and field of view.

SyncMotion is synthetic and inherits the appearance, geometry, animation, traffic, and rendering biases of the underlying simulation environment.
It does not reproduce real sensor noise, rolling shutter, or all exposure and camera-shake effects.
The three views are rendered sequentially, so small temporal offsets may remain between views. Distances are expressed in native simulator units.
Finally, the subject and camera distributions are centered on pedestrians and road vehicles and are not intended to represent every object or motion type in the open world.

\section{Temporal Frequency Analysis of P$^2$-RoPE}
\label{sec:supp_rope_frequency}

In frame-wise attention, synchronized target and source tokens occupy
adjacent rotary positions $a_t=0$ and $a_s=1$. For a temporal frequency
$\omega_k$, the absolute phase difference between the two positions is
\begin{equation}
    \delta_k =
    \left|\operatorname{wrap}_{[-\pi,\pi)}
    \bigl((a_s-a_t)\omega_k\bigr)\right|.
\end{equation}
The 16 lowest-frequency pairs account for 72.7\% of the 22 temporal
frequency pairs in our Wan configuration, and their summed phase
difference accounts for 8.1\% of $\sum_{k=1}^{22}\delta_k$.
We repurpose these 16 pairs (32 channels per head) for patch-wise
projective encoding and retain the remaining temporal pairs and all
spatial pairs.

\section{Streaming Adaptation Details}
\label{sec:supp_swiftcam}

\subsection{Score Models for Streaming Distillation}
The distribution matching stage uses a frozen bidirectional teacher and a trainable auxiliary bidirectional score network, both initialized from the bidirectional SwiftCam checkpoint.
The auxiliary network learns to denoise samples generated by the causal student, using the source video and camera conditions as conditioning inputs.
Its backbone and cross-view modules are jointly optimized.
The student update uses the difference between the auxiliary and teacher predictions, normalized by the mean absolute difference between the generated clean latent and the teacher's clean-latent prediction.
The student's trainable parameters remain restricted to its frame-wise attention modules.

\subsection{Distillation Rollouts and Optimization}
During distillation, the student rolls out 21 latent frames autoregressively.
A denoising exit step is sampled and shared across chunks within a rollout.
Gradients are propagated through the selected denoising evaluation of the final three latent frames, while earlier chunks provide generated temporal context.
After each chunk, its clean prediction is evaluated at zero noise to refresh the temporal caches.

The student and auxiliary score network use learning rates of $2\times10^{-6}$ and $4\times10^{-7}$, respectively.
The auxiliary network is updated every iteration, and the student is updated once every five iterations.
For evaluation of the four-step model, we use the exponential moving average of the student's frame-wise attention parameters.

\section{Baseline Adaptation Details}
\label{sec:supp_baseline_adaptation}

\subsection{Common Protocol and Camera Conventions}

We evaluate all baselines on the same 50 vehicle and 50 pedestrian events from \mbox{SyncMotion}.
Each event contains three calibrated and synchronized views.

For each event, we randomly select two of the six directed source--target view pairs, giving 100 pairs per subject category and 200 pairs in total. The selected pairs are shared across all methods.

All methods are evaluated using the same source video and underlying target camera trajectory, converted to each method's native temporal, spatial, and camera-input format.
Methods requiring text conditioning receive the same event caption.
Target RGB videos are used for computing metrics and are not supplied during inference.

All videos contain 81 frames at 15 fps.
Direct video-to-video methods use resize-to-cover followed by center cropping to $480\times832$ (height $\times$ width).
Camera intrinsics are adjusted consistently with this preprocessing. For methods run at a different generation resolution, we resize their outputs to $480\times832$ for evaluation.

Let $C_f^s,C_f^t\in\mathrm{SE}(3)$ denote the source and target camera-to-world transformations at frame $f$.
The simulator uses the camera basis [right, forward, up], whereas the baseline implementations use the OpenCV basis [right, down, forward].
We convert the camera basis while preserving the camera center.

\subsection{ReCamMaster}

ReCamMaster~\cite{bai2025recammaster} receives the 81-frame source video and a 21-pose target trajectory sampled at frames $f=0,4,\ldots,80$.
Following its released input representation, target poses are expressed relative to the first source camera:
\begin{equation}
\bar C_f^t=(C_0^s)^{-1}C_f^t .
\label{eq:supp_baseline_first_source}
\end{equation}
The upper $3\times4$ block of each pose is flattened to form a $1\times21\times12$ camera tensor.
This preserves its first-frame camera reference when evaluating moving-source videos.

We use Wan2.1-T2V-1.3B with the released step-20K checkpoint, 50 denoising steps, and classifier-free guidance (CFG) 5.0.

We also evaluate ReCamMaster-FT, a variant fine-tuned on SyncMotion.
It uses the same inference settings as the released model.

\subsection{ReDirector}

For ReDirector~\cite{park2026redirector}, we supply the dataset-provided camera calibration and event captions directly, avoiding errors from estimating these inputs.
ReDirector represents both source and target trajectories in the coordinate system of the first source camera:
\begin{equation}
\bar C_f^s=(C_0^s)^{-1}C_f^s,\qquad
\bar C_f^t=(C_0^s)^{-1}C_f^t .
\end{equation}
The first source pose is therefore identity, while subsequent source-camera motion is retained.
Each pose is combined with normalized intrinsics using the released 19-dimensional camera format.
We use the released step-20K checkpoint, 50 denoising steps, and CFG 5.0.

We also evaluate ReDirector-FT, initialized from the released checkpoint and fine-tuned on SyncMotion. The self-attention modules are optimized with AdamW at a learning rate of $10^{-4}$ and an effective batch size of 8. We use the same inference settings as the released model.

\subsection{InfCam}

For InfCam~\cite{kim2025infcam}, we retain the first-source-camera reference in \cref{eq:supp_baseline_first_source} and sample target poses at frames $f=0,4,\ldots,80$. The upper $3\times4$ pose blocks form a $1\times21\times12$ camera tensor.

We adjust the dataset-provided intrinsics to account for the RGB crop and bypass the optional UniDepth estimator.
The model uses the first-frame intrinsics of each view, with its architecture and weights unchanged.
We use the released step-35K checkpoint, 50 denoising steps, and CFG 5.0.

\subsection{CogNVS}

We evaluate CogNVS~\cite{chen2025cognvs} using its geometry-warping and video-inpainting pipeline.
We use estimated source-frame depth for geometric reprojection.
For each frame, source-camera points are mapped to the synchronized target camera using
\begin{equation}
E_f^{s\rightarrow t}=(C_f^t)^{-1}C_f^s.
\label{eq:supp_baseline_warp}
\end{equation}
Performing the warp independently at each timestamp avoids assuming that moving objects remain rigid across frames.
We perform this reprojection at $480\times832$ and then resize the warped video to the $480\times720$ generation resolution.

CogNVS generates 49 frames per inference window.
To cover an 81-frame sequence, we process windows $[0,48]$ and $[32,80]$, where frame indices refer to the full sequence. We retain frames $0$--$40$ from the first output and frames $41$--$80$ from the second, concatenating the retained frames without pixel blending.
The stitched output is resized to $480\times832$ for evaluation.
We use 50 denoising steps and CFG 6.0.

\subsection{TrajectoryCrafter}

TrajectoryCrafter~\cite{yu2025trajectorycrafter} also combines geometric reprojection with generative refinement.

We reproject source frames at $480\times832$ using \cref{eq:supp_baseline_warp}. The warped RGB video and hole masks are then resized to $384\times672$.
Following the released protocol, the model receives these tensors, the event caption, and the first 10 source frames of each 49-frame window.
We use the same two-window inference and frame-selection strategy as for CogNVS, with 50 denoising steps and CFG 6.0.

\subsection{Adaptation Scope}

ReCamMaster, ReDirector, and InfCam retain their first-source-camera references.
CogNVS and TrajectoryCrafter retain their released warping-and-refinement interfaces.
No generative backbone architecture is modified. Only ReCamMaster-FT and ReDirector-FT are fine-tuned on SyncMotion.

\section{Evaluation Details}
\label{sec:supp_evaluation}

\subsection{Visual Quality and Camera Accuracy}
On SyncMotion, PSNR, SSIM, and LPIPS compare generated videos with the synchronized ground-truth target videos at $480\times832$ resolution.
We estimate camera trajectories from the generated videos using ViPE~\cite{huang2025vipe} and compare them with the prescribed target trajectories.
RotErr measures rotation error in degrees.
TransErr measures translation error after scale alignment and normalization by the target trajectory extent, giving a dimensionless measure.

\subsection{Cross-View Consistency}
Cross-view consistency is evaluated between source and generated frames at matching timestamps.
Mat.\ Pix.\ counts high-confidence pixel correspondences obtained using GIM~\cite{xuelun2024gim}.
MEt3R~\cite{asim2025met3r} measures feature consistency through 3D reprojection and is computed on frames with valid overlap.
We report the percentage of frames with valid overlap as MEt3R coverage.
Videos with no valid overlap are excluded from the MEt3R average.
Reporting the error together with coverage indicates both the consistency within valid regions and how frequently the metric can be evaluated.

\subsection{Scene-Motion Groups}
To examine performance under different amounts of scene motion, we group evaluation samples into Short, Medium, and Long according to the cumulative travel distance of the source camera.
The results in each group use the same evaluated source--target pairs across methods.

\subsection{Real-World Evaluation}
We evaluate generalization using videos from DAVIS~\cite{pont2017davis}.
Visual quality is assessed using the Aesthetic Quality and Imaging Quality metrics from VBench~\cite{huang2024vbench}.
We also report camera accuracy and source--target consistency using RotErr, TransErr, Mat.\ Pix., MEt3R, and MEt3R coverage.

\end{document}